\documentclass[10pt,twocolumn,letterpaper]{article}

\usepackage[pagenumbers]{cvpr} 

\definecolor{cvprblue}{rgb}{0.21,0.49,0.74}
\usepackage[pagebackref,breaklinks,colorlinks,allcolors=cvprblue]{hyperref}
\usepackage{hyperref}
\usepackage{url}
\usepackage{graphicx}
\usepackage{amsmath}
\usepackage{amssymb}
\usepackage{booktabs}
\usepackage{xcolor}
\usepackage[table]{xcolor}
\usepackage{pgfplots}
\pgfplotsset{compat=1.18}
\usepackage{natbib}
\usepackage{caption}
\usepackage{pifont}
\usepackage{wrapfig}
\usepackage{fontawesome5}
\usepackage{booktabs}
\usepackage{graphicx}
\usepackage{color}

\usepackage{booktabs}
\usepackage{tabularx}
\usepackage{array}
\usepackage{amssymb}
\usepackage{siunitx}
\newcolumntype{R}{>{\raggedleft\arraybackslash}X}

\newcommand{\xmark}{\ding{55}}
\definecolor{groupblue}{RGB}{235,245,255}
\usepackage{booktabs,tabularx,array}
\newcolumntype{Z}{>{\centering\arraybackslash}X}

\usepackage{amsmath,amssymb}
\usepackage{algorithm}
\usepackage{algpseudocode}

\algrenewcommand\algorithmicindent{1.1em}

\makeatletter
\newcommand{\CPARLine}[1]{%
  \parbox[t]{\dimexpr\linewidth-\ALG@thistlm\relax}{%
    \raggedright\strut #1\strut}}
\makeatother
\newcommand{\CPARState}[1]{\State\CPARLine{#1}}

\algblockdefx{CPARPart}{EndCPARPart}[1]
  {\CPARLine{\textbf{#1}}}{}
\algblockdefx{CPARStage}{EndCPARStage}[1]
  {\CPARLine{\textit{#1}}}{}
\algtext*{EndCPARPart}
\algtext*{EndCPARStage}

\def\confName{CVPR}
\def\confYear{2027}

\title{CPAR: Current-Anchored Future Prediction with Progressive Action Refinement for World Action Models}

\author{%
Qipeng Liu\quad Zeyu Yan\quad Qingbo Duan\quad Haojun Li \quad Wenzhao Lian\\[3pt]
 Shanghai Jiao Tong University \\
}

\begin{document} 
\maketitle
\begin{abstract}
World Action Models (WAMs) have emerged as a promising alternative to Vision--Language--Action (VLA) models by leveraging future evolution information for action generation. However, existing WAMs typically couple the iterative video generation models with a deep action expert, incurring prohibitive denoising costs during inference despite improving action robustness. In this paper, we revisit this design paradigm and propose \textbf{CPAR} (\textbf{C}urrent-Anchored Future \textbf{P}rediction with Progressive \textbf{A}ction \textbf{R}efinement), a simple yet efficient WAM framework that preserves future dynamics while accelerating inference. Specifically, for future prediction, we use the current state with temporally increasing noise levels as the starting point, rather than pure Gaussian noise as in flow matching. This design exploits the spatio-temporal continuity of robotic manipulation, replacing expensive iterative denoising with single-step prediction of essential future dynamics. Furthermore, for action generation, we reduce both video-action feature interaction density and action expert depth. Sparse intrinsic evolution features from the video model are progressively injected into a lightweight action decoder, enabling efficient and robust action generation through a two-step coarse-to-fine refinement process. Experiments demonstrate that CPAR achieves competitive performance and efficiency compared to existing WAMs, reaching success rates of 98.1\% on LIBERO and 78.2\% on LIBERO-Plus, while yielding more than $5\times$ and $9\times$ speedups over FastWAM and FastWAM-IDM, respectively.

\end{abstract}

\section{Introduction}
\label{sec:intro}
\begin{figure}[t]
  \centering
   \includegraphics[width=1.0\linewidth]{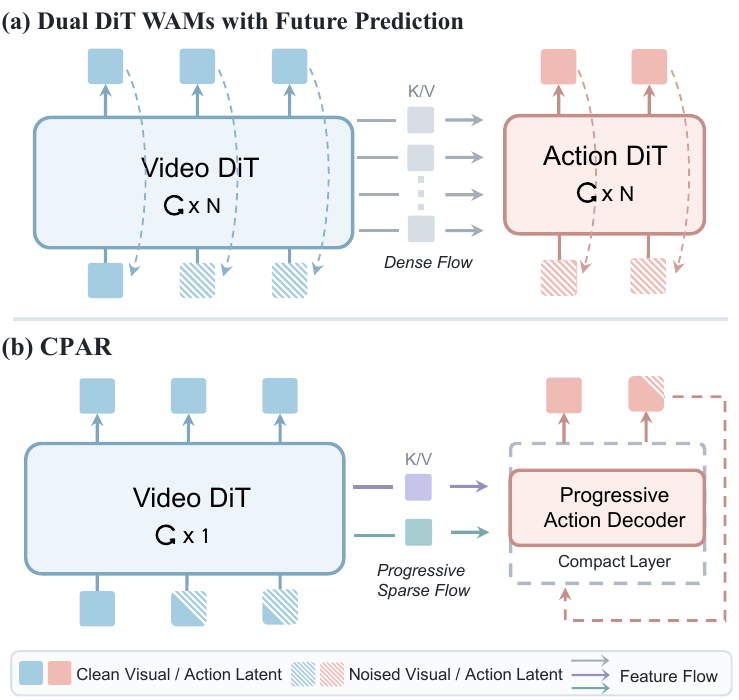}
   \caption{Network architecture of conventional dual-DiT WAMs with future prediction and CPAR. CPAR reduces inference costs by avoiding multi-step denoising for both future video prediction and action generation. }
   \label{fig:teaser}
   
\end{figure}

World Action Models (WAMs)~\cite{dreamzero, vpp, ni2026gigaworld, cosmos, imagewam, lingbot-va} have gradually emerged as a promising alternative to Vision--Language--Action (VLA) models. Unlike VLA models that directly map observations to actions, WAMs leverage visual generation models to supply the action expert with future spatio-temporal scene representations. However, as shown in Figure~\ref{fig:teaser}(a), most existing WAMs follow a dual video-action DiT architecture with flow matching, resulting in substantial inference costs that limit their practical benefits. Consequently, efficiently translating physical interaction knowledge from video generation models into executable actions remains an open challenge.

Recent works have explored reducing inference costs by simplifying future prediction or action generation. For example, FastWAM~\cite{fastwam} decouples future prediction from action inference, retaining explicit video prediction solely during training. Light-WAM~\cite{lightwam} further replaces flow-based action decoding with direct regression. While this design is effective in reducing inference costs, it also sacrifices future dynamics information at test time, resulting in degraded robustness under distribution shifts. In contrast, FasterWAM~\cite{fasterwam} retains implicit future representations through one-step denoising, using multi-layer feature fusion and sparse video-action interactions to balance inference costs and future preservation. DIDO~\cite{dido} further distills multi-step video generation into one-step interaction-centric future prediction with auxiliary supervision from DINOv3~\cite{dinov3} features and object bounding boxes. While the above methods indicate that preserving essential future features can substantially benefit policy performance, existing solutions typically optimize future prediction and action generation as isolated parts. This raises a natural question: \textbf{\textit{Can we preserve essential future dynamics at a low cost while leveraging them for efficient action generation?}}

\begin{figure}[!t]
  \centering
   \includegraphics[width=1.0\linewidth]{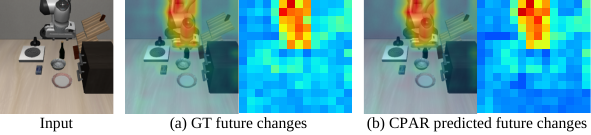}
   \caption{Future feature changes relative to the input observation.}
   \label{fig:motivate}
   \vspace{-0.4cm}
\end{figure}

To answer this question, rather than introducing specific feature fusion mechanisms or adding auxiliary modules, we revisit the iterative generation paradigm and video-action interaction in existing dual-DiT WAMs. First, in context-constrained manipulation tasks, scene evolution exhibits natural spatio-temporal continuity with the current state. The differences between the current and future latents are mainly concentrated in motion-related regions (Figure~\ref{fig:motivate}). Thus, iterative video generation from pure Gaussian noise may be unnecessary. Instead, this continuity can be leveraged to establish a current-to-future prediction shortcut that focuses on the latent difference between current and future states. Second, the deep action decoder also incurs substantial inference costs due to iterative action generation. While dense video-action interactions provide hierarchical feature evolution, they also introduce implicit noise (e.g., action-agnostic background context and shallow noisy features), thereby impeding action learning. Consequently, we explore reducing iterative computation in both the video DiT and action expert, while enabling a compact action decoder to effectively utilize essential evolution features from the video generation model.

In this paper, we instantiate CPAR (\textbf{C}urrent-Anchored Future \textbf{P}rediction with Progressive \textbf{A}ction \textbf{R}efinement), a simple yet effective world action model framework. Specifically, as shown in Figure~\ref{fig:teaser}(b), we initialize future latents from the current observation corrupted with temporally increasing noise rather than pure Gaussian noise. This anchors the prediction to the current state, enabling single-step future prediction while preserving temporal dynamics. The predicted future dynamics are then encoded as key/value (K/V) features for action generation. For efficient decoding, we design a lightweight progressive action decoder. Viewing the internal feature progression of the video DiT as a transition from coarse geometry to fine future details, we extract sparse middle geometry-guided features alongside the final future features as essential evolutionary representations. These context features are progressively injected into the decoder to guide coarse-to-fine action refinement. In this way, the sparse selection retains key future evolutionary dynamics for compact decoder learning, while progressive refinement effectively exploits this hierarchical guidance.

Extensive experiments demonstrate that CPAR achieves a favorable trade-off between efficiency and performance. On simulation benchmarks such as LIBERO and LIBERO-Plus, CPAR attains remarkable success rates of 98.1\% and 78.2\%, respectively, delivering 5.09× and 9.47× speedups over FastWAM and FastWAM-IDM. Furthermore, in real-world controlled comparisons, CPAR exhibits consistent performance improvements over existing WAMs under out-of-distribution (OOD) evaluation.

Our main contributions are summarized as follows:
\begin{itemize}
\item We develop a \emph{current-anchored future prediction} mechanism. It enables single-step current-to-future prediction while preserving essential future dynamics.

\item We design a lightweight \emph{progressive action decoder}. It aligns the coarse-to-fine action refinement with the video feature evolution from coarse geometry to fine future details. This design effectively balances inference efficiency and policy performance.

\item Extensive experiments demonstrate that our framework achieves competitive performance on both simulation benchmarks and real-world evaluation with improved inference efficiency.
\end{itemize}

\section{Related Work}
\label{sec:related_work}

\subsection{World Action Models for Robotic Manipulation}

Vision--Language--Action (VLA) models~\cite{rt2, reconvla, yang2026beyond, efficientvla, zhao2025cot,feng2026spatial,qwenvla} transfer rich semantic knowledge from pretrained vision-language models to robot control, improving policy generalization. However, most VLAs lack explicit modeling of future dynamics in the physical world. World Action Models (WAMs) have emerged as a promising solution to bridge this gap. They leverage the world knowledge in video generation models to provide future physical-world evolution information for action generation. Cascaded methods condition action generation on predicted futures, represented as explicit visual plans~\cite{unipi,susie,avdc} or intermediate video-model features~\cite{vpp,rynnworld,mimicvideo}. In contrast, joint approaches~\cite{lingbotva,videovla,dreamzero,fasterwam_dot} choose to model future prediction and action generation within a shared generative process. CPAR follows the cascaded architecture that predicts future latents anchored in the current observation. Interaction features are then extracted from the video model as the action context and fed into a compact action decoder, which acts as an inverse dynamics module (IDM) to generate executable action chunks.

\begin{figure*}[!t]
  \centering
   \includegraphics[width=1.0\linewidth]{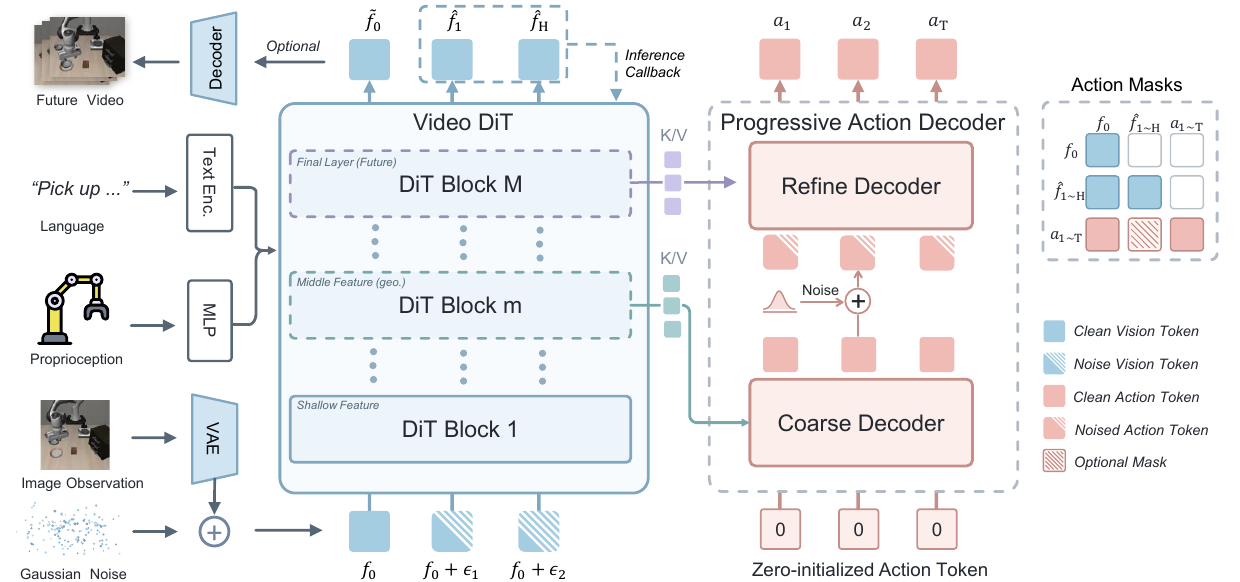}
   \caption{Overview of CPAR. At inference time, CPAR first employs current-anchored initialization for single-step future prediction, encoding the predicted future dynamic latents under the IDM paradigm. For action generation, a lightweight decoder takes middle geometry-guided features and final future features from the video DiT to perform coarse-to-fine action refinement.}
   \label{fig:main}
   \vspace{-0.4cm}
\end{figure*}

\subsection{Efficient Inference for World Action Models}
World Action Models (WAMs)~\cite{vpp2, dreamzero, genie, dreamitate} suffer from high inference latency due to iterative denoising for future dynamics and action generation. To alleviate this problem, recent works~\cite{efficientwam,  1stepwam,fastwam, realtimewam} have explored different ways to accelerate WAM inference. For instance, FastWAM~\cite{fastwam} opts to omit future prediction at test time. Building on this future-free design, Light-WAM~\cite{lightwam} and FasterWAM-DoT~\cite{fasterwam_dot} further incorporate feature fusion to compress representations for lightweight action heads. To retain future dynamic information, FasterWAM~\cite{fasterwam} computes implicit future features once and reuses them across action denoising steps. Flash-WAM~\cite{flashwam} leverages modality-specific consistency for video stream distillation, while DIDO~\cite{dido} distills multi-step video prediction into a single step via auxiliary gripper-object interaction supervision. $\Delta$-flow~\cite{delta} initializes denoising from historical observations rather than Gaussian noise. Although superficially similar to $\Delta$-flow in constructing a video prediction shortcut, CPAR solely adopts current observations as the starting point, avoiding extra history-encoding latency. Beyond video shortcut, CPAR also leverages a lightweight action decoder to progressively interact with the intrinsic evolution features of video DiT, enabling efficient and robust action generation.

\section{Method}
\label{sec:method}

\subsection{Overview}

As shown in Fig.~\ref{fig:main}, CPAR consists of a video DiT and a lightweight progressive action decoder. The forward process can be divided into two parts. (1) \textit{Current-Anchored Future Prediction.} The video DiT first predicts future visual latents in a single forward pass. Then the predicted future latents are re-encoded together with the current observation by the video DiT to extract scene evolution features as action context. (2) \textit{Progressive Action Refinement.} The lightweight action decoder selectively leverages middle- and final-layer evolution features for coarse action prediction and subsequent refinement, respectively.

\subsection{Current-Anchored Future Prediction}
\label{sec:current_denoising}
Following the IDM paradigm~\cite{fastwam}, the video DiT serves as both a future predictor and an action context encoder during training and inference. The video DiT inference process consists of two stages: one-step future dynamics prediction and action K/V feature encoding.

\noindent\textbf{Future Dynamics Prediction.}
To exploit the spatio-temporal continuity between current and future dynamics in the latent space, we use the current visual latent as a shared anchor and progressively increase the noise level across future horizons. The video DiT then directly predicts the clean future dynamic latents in one step.

Specifically, at timestep $t$, given the current observation latent $f_t$ and future horizons $H$ at the VAE latent resolution, we construct the initial future latent sequence $\tilde F_t=(\tilde f_{t+h})_{h\in H}$ by perturbing $f_t$:
\begin{equation}
\tilde f_{t+h}
=
(1-\sigma_h)f_t+\sigma_h\epsilon_h,
\qquad
\epsilon_h\sim\mathcal N(0,I),
\label{eq:current_anchor}
\end{equation}
where $\sigma_h$ is a fixed, horizon-dependent noise coefficient that increases with $h$. This provides distinct initialization conditions across prediction horizons while maintaining a shared reference to the current scene. The video DiT then jointly processes the clean current latent and the initialized future latents, together with their corresponding noise-level conditions, to directly predict the clean future latents:
\begin{equation}
\hat F_t
=
\pi_{\theta_v}
\left(
[f_t,\tilde F_t],
\sigma\mid s_t,l
\right),
\label{eq:future_prediction}
\end{equation}
where $\hat F_t=(\hat f_{t+h})_{h\in H}$ denotes the predicted future latent sequence, $\sigma=(0,(\sigma_h)_{h\in H})$ specifies the noise-level conditioning for the current and future latents, and $s_t$ and $l$ denote the robot proprioception and language instruction, respectively. The video prediction objective is optimized via
\begin{equation}
\mathcal L_{\mathrm{video}}
=
\mathbb E_{\mathcal D,\epsilon}
\left[
\frac{1}{|H|}
\sum_{h\in H}
\operatorname{MSE}
\left(
\hat f_{t+h},f_{t+h}^{\mathrm{gt}}
\right)
\right],
\label{eq:video_prediction_loss}
\end{equation}
where $\epsilon=\{\epsilon_h\}_{h\in H}$ denotes the set of sampled Gaussian noise variables, $\mathcal D$ is the training data distribution, and $f_{t+h}^{\mathrm{gt}}$ is the VAE-encoded future target latent.

This design establishes a shortcut mapping from the current latent to future dynamics, enabling the model to learn temporal changes while preserving the final complete future latents for reconstruction. Moreover, the video DiT can implicitly capture both static context and dynamic evolution without additional supervision or task-specific modules.

\noindent\textbf{K/V Feature Encoding.}
Following the IDM\cite{fastwam} paradigm, we further exploit the predicted future latent to extract K/V features as action context. Specifically, we concatenate the future latents with the current latent and feed them back into the video DiT to extract the interaction K/V features. This allows the video DiT to transform predicted scene evolution into hierarchical features for subsequent action generation. During training, the predicted future latents used for K/V encoding are replaced with ground-truth future latents perturbed by noise matching the action refinement level. Motivated by recent studies~\cite{wu2026geometry,3dmuch}, representations within the video DiT exhibit a hierarchical evolution, progressing from coarse scene geometry in middle layers to fine-grained future details in the final layers. To efficiently utilize this evolutionary information in a compact decoder, we select two representative layers for sparse video-action interaction. Formally, for an $M$-layer video DiT, we extract the middle geometric feature $Z_t^g$ from layer $m$ and the final future feature $Z_t^f$ from final layer $M$. Here, $Z_t^g$ captures geometry-guided scene structure, while $Z_t^f$ encodes fine-grained future dynamics. We use these two features as separate K/V contexts to condition progressive action generation in the lightweight action decoder.

\subsection{Progressive Action Refinement}
\label{sec:action_refinement}

To exploit the evolutionary K/V features introduced in Section~\ref{sec:current_denoising}, we implement the separate minimal iterative process (MIP)~\cite{mip} in a lightweight progressive action decoder. The decoder consists of two blocks: a coarse block $\Phi_c$ and a refinement block $\Phi_r$. The two blocks share the same architecture with distinct training objectives and are cascaded during inference. Concretely, the middle geometric feature is first injected into the coarse block to generate an initial action. Then, during inference, the refinement block uses the final future feature to refine this initial action into the final action chunk $A_t=(a_{t+j})_{j\in T}$, where $T$ denotes the action horizon. This decoupled design alleviates the instability of a lightweight decoder in learning large-span features. It also preserves the hierarchical co-evolution between action and video representations, as in the dual-DiT framework.

\noindent\textbf{Coarse Action Generation.}
First, the coarse block generates an initial action estimate conditioned on the middle geometric feature $Z_t^g$. We initialize the action input with zeros and supervise the prediction using the ground-truth action chunk:
\begin{equation}
\begin{aligned}
\hat A_t^{\mathrm{coarse}}
&=
\Phi_c
\left(
\mathbf{0}\mid Z_t^g
\right),\\
\mathcal L_{\mathrm{coarse}}
&=
\ell_{\mathrm{act}}
\left(
\hat A_t^{\mathrm{coarse}},
A_t^{\mathrm{gt}}
\right),
\end{aligned}
\label{eq:coarse_action}
\end{equation}
where $\mathbf{0}$ and $A_t^{\mathrm{gt}}$ denote an all-zero action chunk and the ground-truth action chunk, respectively. Here, $\ell_{\mathrm{act}}$ denotes the action regression loss.

\noindent\textbf{Future Action Refinement.}
During training, we perturb the ground-truth action chunk with Gaussian noise and use the perturbed chunk as the refinement input:
\begin{equation}
\begin{aligned}
\hat A_{t,\mathrm{train}}^{\mathrm{refine}}
&=
\Phi_r
\left(
A_t^{\mathrm{gt}}+\epsilon_a
\mid Z_t^f
\right),\\
\mathcal L_{\mathrm{refine}}
&=
\ell_{\mathrm{act}}
\left(
\hat A_{t,\mathrm{train}}^{\mathrm{refine}},
A_t^{\mathrm{gt}}
\right),
\end{aligned}
\label{eq:refine_action}
\end{equation}
where $\epsilon_a$ denotes Gaussian noise, with each entry independently sampled from $\mathcal N(0,0.1^2)$. Following the principle of train-inference asymmetry in MIP, the refine block takes the coarse action prediction as input at inference. We then feed the final future feature $Z_t^f$ into this block as K/V context:
\begin{equation}
\hat A_t^{\mathrm{refine}}
=
\Phi_r
\left(
\hat A_t^{\mathrm{coarse}}
\mid Z_t^f
\right).
\label{eq:refine_inference}
\end{equation}
Here, $\hat A_t^{\mathrm{refine}}$ denotes the final refined action chunk. Both blocks directly predict the complete action chunk and are jointly optimized using the average of their stage-wise regression losses:
\begin{equation}
\mathcal L_{\mathrm{action}}
=
\frac{1}{2}
\left(
\mathcal L_{\mathrm{coarse}}
+
\mathcal L_{\mathrm{refine}}
\right).
\label{eq:action_loss}
\end{equation}
Here, $\mathcal L_{\mathrm{action}}$ denotes the overall action prediction objective, and $\ell_{\mathrm{act}}$ is implemented as the mean squared error over valid action entries using the padding mask.

\begin{table*}[t]
\centering
\caption{
Comparison on LIBERO and LIBERO-Plus benchmarks.
Results are success rates (\%). Emb. PT. denotes large-scale embodied pretraining.
The best results in each column of each group are highlighted in \textbf{bold}. }
\label{tab:liberoplus}

\resizebox{\textwidth}{!}{%
\begin{tabular}{lcccccccccccccc}
\toprule

& & \multicolumn{5}{c}{LIBERO}
& \multicolumn{8}{c}{LIBERO-Plus} \\

\cmidrule(lr){3-7}
\cmidrule(lr){8-15}

Method & PT.
& Spatial & Object & Goal & Long & Avg.
& Camera & Robot & Lang. & Light
& Backg. & Noise & Layout & Avg. \\

\midrule

 \rowcolor{groupblue}
\multicolumn{15}{c}{
\emph{Vision--Language--Action Models}} \\

\noalign{\vskip 0.5ex}

WorldVLA~\cite{worldvla}
& \xmark
& 87.6 & 96.2 & 83.4 & 60.0 & 81.8
& 0.1 & 27.9 & 41.6 & 43.7
& 17.1 & 10.9 & 38.0 & 25.0 \\

UniVLA~\cite{univla}
& \checkmark
& 96.5 & 96.8 & 95.6 & 92.0 & 95.2
& 1.8 & 46.2 & 69.6 & 69.0
& 81.0 & 21.2 & 31.9 & 42.9 \\

$\pi_{0}$~\cite{pi0}
& \checkmark
& 96.8 & 98.8 & 95.8 & 85.2 & 94.1
& 13.8 & 6.0 & 58.8 & 85.0
& 81.4 & 79.0 & 68.9 & 53.6 \\

OpenVLA-OFT~\cite{openvla}
& \checkmark
& 97.6 & 98.4 & \textbf{97.9} & 94.5 & 97.1
& 56.4 & 31.9 & 79.5 & 88.7
& 93.3 & 75.8 & 74.2 & 69.6 \\

X-VLA~\cite{xvla}
& \checkmark
& 98.2 & 98.6 & 97.8 & \textbf{97.6} & 98.1
& 23.4 & \textbf{89.7} & 75.7 & 88.2
& \textbf{96.0} & 62.7 & 71.8 & 70.5 \\

MemoryVLA~\cite{memoryvla}
& \checkmark
& 98.4 & 98.4 & 96.4 & 93.4 & 96.7
& 42.7 & 44.9 & \textbf{84.4} & 92.8
& 95.0 & 62.1 & \textbf{84.7} & 70.2 \\

AVA-VLA~\cite{avavla}
& \checkmark
& \textbf{99.2} & \textbf{99.6} & \textbf{97.9} & 96.2 & \textbf{98.2}
& \textbf{69.4} & 34.9 & 81.5 & \textbf{97.5}
& 94.1 & \textbf{79.1} & 78.3 & \textbf{74.7} \\

\midrule

\rowcolor{groupblue}
\multicolumn{15}{c}{
\emph{World Action Models}} \\

\noalign{\vskip 0.5ex}

FastWAM~\cite{fastwam}
& \xmark
& 98.2 & \textbf{100.0} & 97.0 & 95.2 & 97.6
& 16.4 & 44.5 & 68.9 & 78.2
& 53.7 & 37.7 & 60.7 & 51.5 \\

FastWAM-IDM~\cite{fastwam}
& \xmark
& 99.0 & 99.2 & 98.0 & 97.2 & 98.4
& 48.7 & 73.4 & 94.4 & 73.9
& 66.9 & 54.3 & 82.1 & 70.5 \\

4D-WAM~\cite{4dwam}
& \xmark
& 98.8 & 99.5 & \textbf{98.6} & 97.4 & 98.6
& 45.2 & 64.3 & 90.6 & 94.3
& 57.7 & 69.1 & 79.2 & 71.0 \\

FastWAM-Joint ($\Delta$-flow)~\cite{delta}
& \xmark
& 98.0 & 99.8 & 97.8 & \textbf{98.2} & 98.5
& 52.2 & 70.5 & 90.6 & 90.0
& 67.0 & 59.3 & 80.5 & 72.9 \\

SG-WAM~\cite{sgwam}
& \xmark
& 99.4 & 99.8 & \textbf{98.6} & 96.2 & 98.5
& 58.6 & 48.9 & 81.4 & 89.8
& \textbf{86.1} & 80.7 & 74.2 & 73.0 \\

FasterWAM~\cite{fasterwam}
& \xmark
& 99.6 & 99.8 & 98.2 & \textbf{98.2} & \textbf{99.0}
& 53.8 & 71.6 & 94.7 & 96.3
& 61.3 & 63.6 & 79.1 & 73.6 \\

DreamWAM~\cite{dreamwam}
& \xmark
& 99.6 & 99.8 & \textbf{98.6} & 97.6 & 98.9
& 53.8 & 63.6 & \textbf{94.8} & \textbf{96.7}
& 71.6 & 67.2 & 80.7 & 75.5 \\

Motus~\cite{motus}
& \checkmark
& 96.8 & 99.8 & 96.6 & 97.6 & 97.7
& 48.0 & \textbf{88.0} & 89.0 & 83.0
& 78.0 & 57.0 & \textbf{89.0} & 76.0 \\

DIDO~\cite{dido}
& \xmark
& \textbf{99.8} & 99.6 & \textbf{98.6} & 98.0 & \textbf{99.0}
& 45.3 & 74.3 & 94.4 & 96.6
& 72.7 & 75.0 & 83.3 & 76.6 \\


\rowcolor{gray!13}
\textbf{CPAR (Ours)}
& \xmark
& 98.8 & \textbf{100.0} & 97.6 & 95.8 & 98.1
& \textbf{59.9} & 66.8 & 91.0 & \textbf{96.7}
& 68.9 & \textbf{83.1} & 81.4 & \textbf{78.2} \\

\bottomrule
\end{tabular}%
}
\vspace{-0.2cm}
\end{table*}

\begin{figure*}[t]
  \centering
   \includegraphics[width=1.0\linewidth]{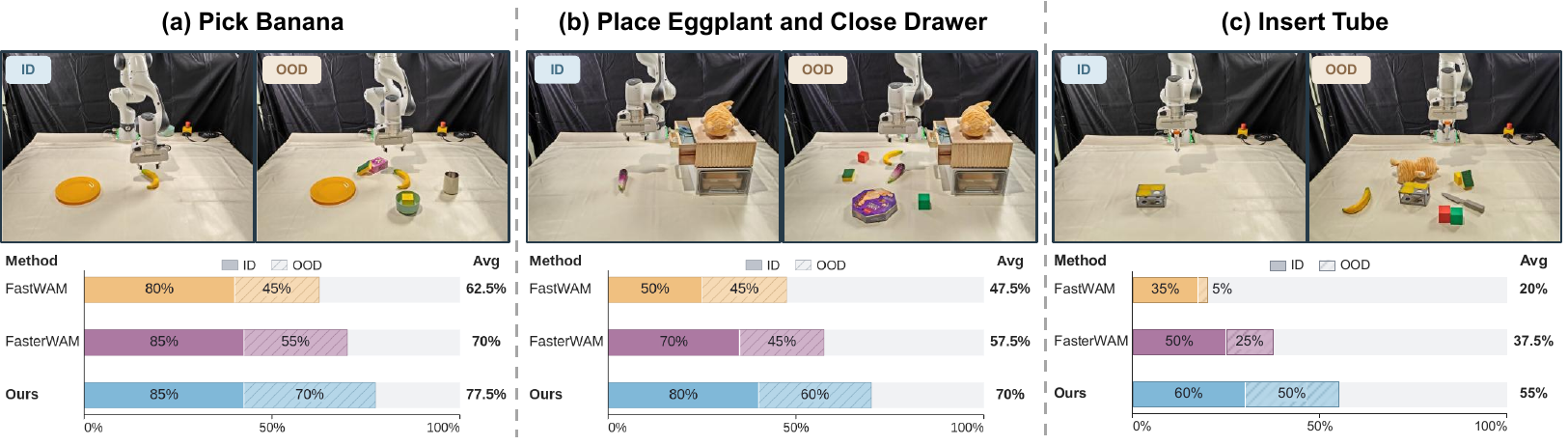}
   \caption{Real-world rollout examples and success rates (\%) on three tasks under ID and OOD settings.}
   \label{fig:exp_real}
   \vspace{-0.4cm}
\end{figure*}

\subsection{Training Objective and Inference Pipeline}
\label{sec:training_inference}
During training, the objectives for future prediction and action generation are optimized jointly:
\begin{equation}
\mathcal{L}
=
\mathcal{L}_{\mathrm{video}}
+
\mathcal{L}_{\mathrm{action}}.
\label{eq:total_loss}
\end{equation}
During inference, the video DiT first predicts the future latents and re-encodes them together with the current observation latent. It then extracts the middle- and final-layer features, $\mathbf{Z}_t^g$ and $\mathbf{Z}_t^f$, respectively, as K/V contexts for action generation. Conditioned on these features, the progressive action decoder generates the final action chunk via coarse-to-fine refinement.

\section{Experiment}

\subsection{Implementation Details}
We initialize the video backbone using the 30-layer ($M=30$) video DiT from Wan2.2-5B~\cite{wan} and reuse its VAE and text encoder. Both the video and action sequence lengths are set to 32, with a video sampling stride and a VAE temporal downsampling factor of 4. After downsampling, the length of the future slots is 2. The action decoder consists of a 4-layer Transformer with a hidden dimension of 768, where the coarse and refinement blocks each comprise two layers. We select layer $m = 20$ as the middle geometric layer, and compress the interaction K/V features to $5\times5$ via adaptive average pooling. The two future latent inputs are initialized as copies of the current latent with noise coefficients of $[0.5, 0.8]$. Following the training setup of FastWAM~\cite{fastwam}, future latents are masked with a probability of 0.5 during training, and Gaussian noise with a standard deviation of 0.1 is added to the ground-truth future latents. Both the video DiT and action decoder are jointly optimized using video and action losses. 
For simulation and real-world experiments, the model is trained for 10 and 30 epochs, respectively. All training is conducted on eight A100 GPUs with a global batch size of 64, using the AdamW optimizer with a learning rate of $10^{-4}$.

\subsection{Experiment Setup}
We evaluate CPAR on three simulation benchmarks: LIBERO\cite{libero} for in-distribution (ID) evaluation, LIBERO-Plus\cite{liberoplus} and LIBERO-Pro\cite{libero_pro} for out-of-distribution (OOD) evaluation, as well as three types of real-world manipulation tasks. Success rate is used as the primary evaluation metric. For simulation, we train on the LIBERO dataset and zero-shot evaluate on LIBERO-Plus and LIBERO-Pro. Real-world experiments are conducted on a single-arm Franka FR3 robotic platform, comprising three representative tasks: (1) pick-and-place: picking up and placing a banana; (2) articulated-object interaction: placing an eggplant into a drawer and closing it; and (3) insertion: inserting a test tube into a test tube rack. These tasks provide a diverse evaluation of real-world policy performance. For training, we collect 50 demonstrations per task via teleoperation. Each task is evaluated over 40 trials, comprising 20 ID trials and 20 OOD trials, where ID settings involve in-domain position variations, and OOD perturbations introduce randomized multi-object placements and position shifts.

\begin{table}[t]
\centering
\caption{Success rates (\%) on LIBERO-Pro benchmark. Avg. is the mean over the four categories. PT. denotes large-scale embodied pretraining.}
\label{tab:libero_pro}
\small
\setlength{\tabcolsep}{2.5pt}
\renewcommand{\arraystretch}{1.08}

\begin{tabularx}{\columnwidth}{
>{\raggedright\arraybackslash}p{0.30\columnwidth}
*{6}{>{\centering\arraybackslash}X}
}
\toprule
Method & PT. & Obj. & Pos. & Sem. & Task & Avg. \\
\midrule

\rowcolor{groupblue}
\multicolumn{7}{c}{\textit{Vision--Language--Action Models}} \\

$\pi_0$~\cite{pi0} & \checkmark & 90.5 & 0.0 & 90.5 & 0.0 & 45.3 \\
X-VLA~\cite{xvla} & \checkmark & 79.0 & 0.8 & 96.8 & 6.8 & 45.8 \\
VLA-Adapter~\cite{Vla-adapter} & \xmark & 73.8 & 0.0 & 90.8 & \textbf{19.8} & 46.1 \\
OpenVLA~\cite{openvla} & \checkmark & 93.0 & 0.0 & \textbf{97.3} & 0.0 & 47.6 \\
starVLA~\cite{starvla} & \xmark & 76.7 & 2.8 & 94.9 & 17.8 & 48.0 \\
$\pi_{0.5}$~\cite{pi05} & \checkmark & \textbf{96.0} & \textbf{20.8} & 95.8 & 0.8 & \textbf{53.3} \\

\midrule

\rowcolor{groupblue}
\multicolumn{7}{c}{\textit{World Action Models}} \\

FastWAM~\cite{fastwam} & \xmark & 73.0 & 0.1 & 82.9 & 14.9 & 42.7 \\
PatchWAM~\cite{patchwam} & \xmark & 80.8 & 8.8 & 96.8 & 5.0 & 47.9 \\
Flex-$\pi$~\cite{flexpi} & \xmark & \textbf{87.3} & \textbf{11.8} & \textbf{98.3} & 5.0 & \textbf{50.6} \\

\rowcolor{gray!13}
\textbf{CPAR} & \xmark & 82.9 & 0.6 & 95.6 & \textbf{22.2} & 50.3 \\

\bottomrule
\end{tabularx}
\vspace{-0.2cm}
\end{table}

\begin{table}[t]
\centering
\small
\caption{Comparison on the inference latency (ms). Video and Action represent the latency of video DiT and action expert.}
\label{tab:latency}

\setlength{\tabcolsep}{2.5pt}
\renewcommand{\arraystretch}{1.12}

\begin{tabularx}{\columnwidth}{
>{\hsize=2.4\hsize\raggedright\arraybackslash}X
*{4}{>{\hsize=0.65\hsize\centering\arraybackslash}X}
}
\toprule
Model & VAE & Video & Action & Overall \\
\midrule

FastWAM
& 8.38 & 41.02 & 406.63 & 465.53 \\

FastWAM-IDM
& 8.32 & 436.66 & 408.14 & 865.86 \\

FastWAM-Joint
& 8.23 & -- & -- & 789.17 \\

FasterWAM
& 8.16 & 42.31 & 282.42 & 342.26 \\

FastWAM-Joint ($\Delta$-flow)
& 49.29 & -- & -- & 136.14 \\

\rowcolor{gray!13}
CPAR
& 8.09 & 78.88 & 2.78 & \textbf{91.47} \\

\bottomrule
\end{tabularx}
\vspace{-0.3cm}
\end{table}

\subsection{Main Results}
\subsubsection{Simulation Benchmark.}

Table~\ref{tab:liberoplus} reports the results on the four standard LIBERO task suites (ID) and seven perturbation categories of LIBERO-Plus (OOD). For a controlled comparison, we evaluate FastWAM-Joint ($\Delta$-flow) using the same future prediction horizon as CPAR. On LIBERO, CPAR achieves a competitive average success rate of 98.1\%, performing on par with existing WAMs and comparing favorably with several VLA methods with large-scale embodied pretraining, such as UniVLA and MemoryVLA.

Beyond in-distribution performance, robustness under distribution shifts provides a more challenging test of policy generalization. On LIBERO-Plus, CPAR achieves an overall success rate of 78.2\%, outperforming FastWAM by 26.7 percentage points and surpassing DreamWAM and DIDO, which rely on auxiliary 3D geometric and interaction supervision, respectively. These findings indicate that robust policy learning benefits not only from additional geometric supervision but also from effectively leveraging the spatio-temporal representations already acquired by video foundation models. We further evaluate our method on LIBERO-Pro under the standard four-perturbation setting. As shown in Table~\ref{tab:libero_pro}, CPAR achieves favorable performance over FastWAM with reduced inference latency. Moreover, it performs competitively with Flex-$\pi$ despite using no 3D geometric supervision. Overall, CPAR demonstrates robust generalization across diverse visual and environmental perturbations while preserving inference efficiency. See Sec.~\ref{sec:latency} for the efficiency analysis.

\subsubsection{Real-world Evaluation.}

Figure~\ref{fig:exp_real} shows real-world ID and OOD examples and the corresponding success rates. CPAR achieves the best average success rates on all three tasks, reaching 77.5\%, 70.0\%, and 55.0\%, respectively. On the easy Pick Banana task, all methods perform similarly in the ID setting. However, CPAR shows clear gains in OOD, especially on the harder Insert Tube task, where it reaches 50\%, compared with 25\% for FasterWAM and 5\% for FastWAM. CPAR also improves OOD success rate over FasterWAM from 55\% to 70\% on Pick Banana and from 45\% to 60\% on Place Eggplant and Close Drawer. We attribute this advantage to current-anchored future learning, which focuses on future changes and may reduce sensitivity to static variations.

\begin{table*}[t]
\centering
\small
\setlength{\tabcolsep}{4pt}
\renewcommand{\arraystretch}{1.08}
\caption{Ablation study of current-anchored future prediction
(CFP) and progressive action decoder (PAD).}
\label{tab:component_ablation}

\begin{tabularx}{0.95\textwidth}{
>{\centering\arraybackslash}p{0.9cm}
@{\hspace{0.15cm}}
>{\centering\arraybackslash}p{0.9cm}
@{}
p{1.6cm}
@{\hspace{2\tabcolsep}}
*{8}{>{\centering\arraybackslash}X}
}
\toprule
CFP & PAD & & Camera & Robot & Lang. & Light &
Backg. & Noise & Layout & Avg. \\
\midrule

$\times$ & $\times$ & &
48.66 & \textbf{73.42} & 94.40 & 73.91 &
66.91 & 54.28 & 82.10 & 70.53 \\

$\checkmark$ & $\times$ & &
\textbf{71.75} & 43.28 & 84.32 & 95.45 &
\textbf{76.20} & 60.71 & 75.02 & 72.39 \\

$\times$ & $\checkmark$ & &
60.73 & 71.61 & \textbf{94.99} & 86.87 &
63.38 & 74.39 & \textbf{84.13} & 76.59 \\

\rowcolor{gray!13}
$\checkmark$ & $\checkmark$ & &
59.85 & 66.84 & 90.96 & \textbf{96.67} &
68.87 & \textbf{83.07} & 81.38 & \textbf{78.23} \\

\bottomrule
\end{tabularx}
\vspace{-0.2cm}
\end{table*}

\begin{table*}[t]
\centering
\small
\setlength{\tabcolsep}{4pt}
\renewcommand{\arraystretch}{1.08}
\caption{Ablation study on noise initialization for current-anchored future prediction. Results are success rates (\%) on LIBERO-Plus.}
\label{tab:noise_ablation}

\begin{tabularx}{0.95\textwidth}{
p{3.55cm}
*{8}{>{\centering\arraybackslash}X}
}
\toprule
Noise Level & Camera & Robot & Lang. & Light &
Backg. & Noise & Layout & Avg. \\
\midrule

$[0.5, 0.5]$ &
46.97 & \textbf{68.58} & 92.00 & 96.15 &
63.10 & 71.64 & 81.05 & 74.21 \\

\rowcolor{gray!13}
$[0.5, 0.8]$ &
\textbf{59.85} & 66.84 & 90.96 & \textbf{96.67} &
\textbf{68.87} & \textbf{83.07} & \textbf{81.38} & \textbf{78.23} \\

$[0.8, 0.8]$ &
56.29 & 64.84 & \textbf{92.19} & 95.80 &
56.60 & 81.57 & 80.52 & 75.40 \\

Gaussian Initialization &
46.86 & 64.95 & 90.72 & 95.78 &
57.84 & 71.90 & 73.88 & 71.70 \\

\bottomrule
\end{tabularx}
\vspace{-0.2cm}
\end{table*}

\begin{table*}[!t]
\centering
\small
\setlength{\tabcolsep}{4pt}
\renewcommand{\arraystretch}{1.08}
\caption{Ablation results on the feature flow direction of middle geometric features (MF) and final future features (FF). C and R denote the coarse and refinement blocks, respectively. Regression represents direct regression with the action decoder without coarse-to-refinement.}
\label{tab:feature_flow}

\begin{tabularx}{0.95\textwidth}{
p{3.55cm}
*{8}{>{\centering\arraybackslash}X}
}
\toprule
Feature Flow & Camera & Robot & Lang. & Light &
Backg. & Noise & Layout & Avg. \\
\midrule

$\text{MF Only} \rightarrow C,R$ &
53.22 & 64.58 & 90.63 & 92.29 &
59.29 & 70.83 & 79.80 & 72.95 \\

$\text{FF Only} \rightarrow C,R$ &
51.47 & 60.97 & 88.16 & 94.66 &
63.29 & 73.45 & 77.05 & 72.72 \\

$\text{MF},\text{FF} \rightarrow \text{Regression}$ &
41.34 & 60.97 & 88.42 & 95.97 &
59.01 & 70.89 & 75.67 & 70.33 \\

$\text{MF},\text{FF} \rightarrow C+R$ &
48.12 & 62.89 & \textbf{91.56} & 94.58 &
48.11 & 68.18 & 79.18 & 70.37 \\

$\text{FF} \rightarrow C,\;\text{MF} \rightarrow R$ &
55.35 & \textbf{67.81} & 91.09 & 94.48 &
66.36 & 81.45 & 80.72 & 76.75 \\

\rowcolor{gray!13}
$\text{MF} \rightarrow C,\;\text{FF} \rightarrow R$ &
\textbf{59.85} & 66.84 & 90.96 & \textbf{96.67} &
\textbf{68.87} & \textbf{83.07} & \textbf{81.38} & \textbf{78.23} \\

\bottomrule
\end{tabularx}
\vspace{-0.2cm}
\end{table*}

\subsubsection{Inference Latency.}
\label{sec:latency}
To evaluate CPAR's inference efficiency, we profile its main components and overall latency on a single A100 GPU using $224 \times 448$ LIBERO-style observations. Latency is averaged over 50 forward passes after 10 warm-up iterations. Since FastWAM-Joint and FastWAM-Joint ($\Delta$-flow) perform joint video-action prediction, their visual and action latencies cannot be isolated, so only the VAE and overall latency are reported. FastWAM-IDM uses all 10 denoising steps to obtain future dynamics.

As shown in Table~\ref{tab:latency}, CPAR achieves an overall latency of 91.47 ms while retaining the full future-dynamics representation, yielding 5.09$\times$ and 9.47$\times$ speedups over FastWAM and FastWAM-IDM, respectively. This efficiency is largely attributed to the progressive action decoder, which reduces action-generation latency to 2.78 ms, over 100$\times$ lower than FasterWAM. Under the same future horizon, CPAR also reduces overall latency by 250.79 ms compared with FasterWAM and 44.67 ms compared with FastWAM-Joint ($\Delta$-flow). The visual branch takes 78.88 ms. Like FastWAM-IDM, it requires two Video DiT forward passes for future dynamics prediction and action K/V extraction, respectively. The first future prediction pass has a latency comparable to that of FasterWAM. Meanwhile, current-anchored prediction incurs about 8 ms of VAE encoding overhead, comparable to other WAMs, whereas $\Delta$-flow requires 49.29 ms due to additional history encoding. Together with the preceding performance results, these findings suggest that CPAR effectively balances performance and inference efficiency.

\subsection{Ablation Studies}

\subsubsection{Core Components Ablation}

Table~\ref{tab:component_ablation} separates the contributions of the current-anchored future prediction (CFP) and the progressive action decoder (PAD). Without either component, the baseline success rate stands at 70.53\%. Using CFP alone yields a modest improvement to 72.39\%. This demonstrates that single-step, current-anchored future prediction does not suffer from hierarchical feature degradation that would harm policy performance; instead, it helps mitigate certain stochastic noise. Conversely, keeping the video iterative denoising while incorporating PAD improves the success rate to 76.59\%, illustrating that PAD effectively exploits the intrinsic evolutionary features of the video model while maintaining a lightweight design. When combining CFP with PAD, the success rate is further improved to 78.23\%, outperforming PAD alone by 1.64 points. These results indicate that explicit future prediction provides complementary scene evolution cues for progressive action refinement, leading to more robust action generation.

\subsubsection{Temporal Noise}
To investigate the effect of temporally increasing noise levels, we compare different noise initialization strategies in Table \ref{tab:noise_ablation}. Using a uniform noise level across all future horizons achieves 74.21\% and 75.40\% with noise levels of 0.5 and 0.8, respectively. In contrast, gradually increasing the noise from 0.5 for near-future latents to 0.8 for distant-future latents achieves the best performance of 78.23\%, outperforming the stronger uniform setting by 2.83 percentage points. A uniform noise level treats all future horizons equally, failing to account for the increasing temporal variations as the prediction horizon grows. Our progressive schedule instead preserves more information from the current observation for near-future prediction while allowing greater deviations for distant futures. This provides horizon-specific initializations that better reflect the temporal evolution of the scene, leading to more effective future prediction.

\subsubsection{Feature Flow}
Table~\ref{tab:feature_flow} presents the ablation results on how video-action interaction affects performance. Specifically, we examine different ways of routing the middle geometric feature (MF) and the final future feature (FF) into the action decoder. Because a single layer provides insufficient cues and naive fusion fails to decouple stage-specific roles, using either feature alone or simply combining both brings limited gains. Here, $\rightarrow$ denotes the K/V feature flow direction. Notably, reversing the feature assignment (FF $\rightarrow$ C, MF $\rightarrow$ R) achieves 76.75\%, falling 1.48 percentage points below our design (MF $\rightarrow$ C, FF $\rightarrow$ R). This indicates that differentiated feature utilization improves policy performance, whereas reversing the order to use coarse geometry for refinement yields limited benefits. The middle feature provides geometric cues for establishing an initial action estimate, while the final feature captures richer future dynamics for subsequent refinement. By matching these features to their respective stages, our progressive K/V interaction better exploits complementary cross-layer information and achieves the highest performance of 78.23\%.

\begin{figure}[t]
  \centering
   \includegraphics[width=0.85\linewidth]{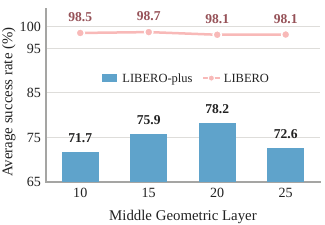}
   \caption{Comparison on different middle layers.}
   \label{fig:exp_layer}
   \vspace{-0.2cm}
\end{figure}

\begin{figure}[t]
  \centering
   \includegraphics[width=1.0\linewidth]{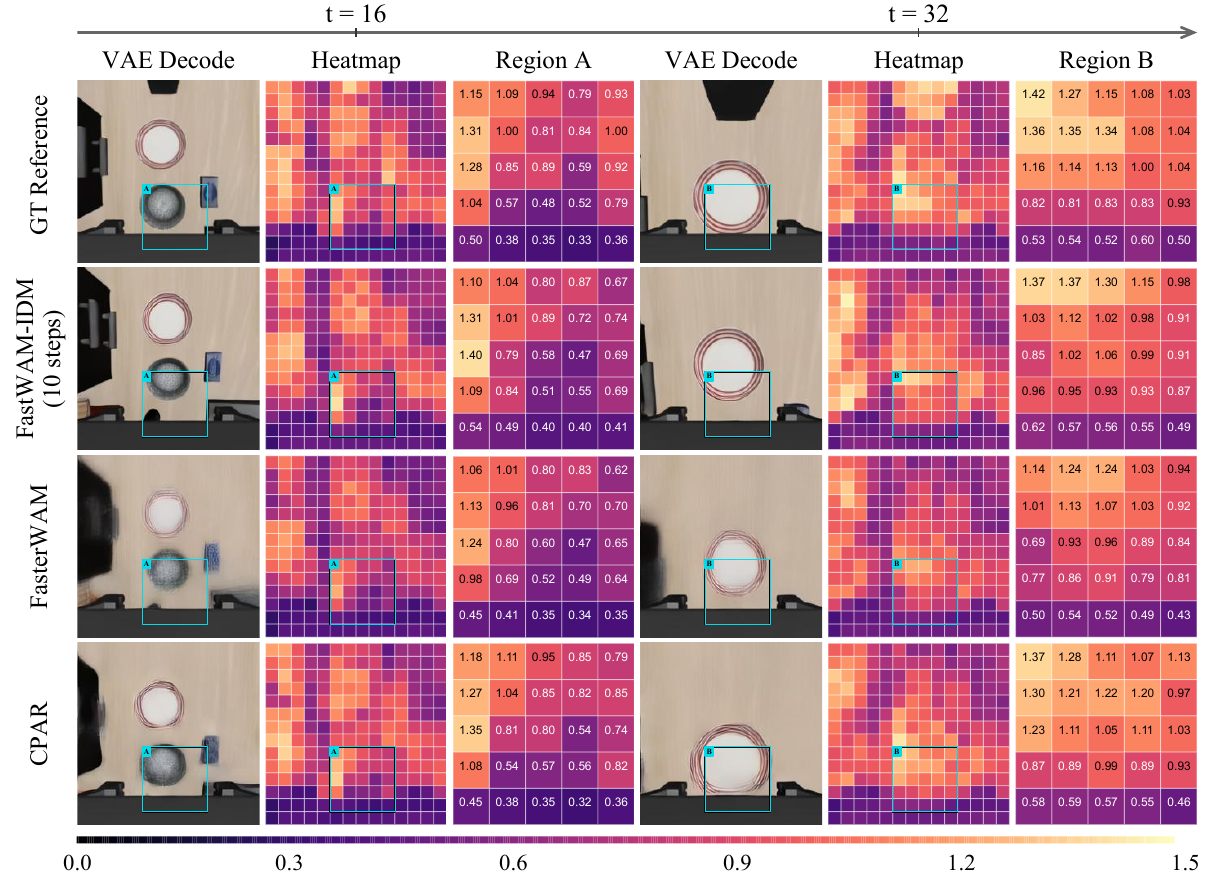}
   \caption{Visualization of future predictions and reconstructions on LIBERO-Plus. From top to bottom: GT Reference, FastWAM-IDM (10-step full denoising), FasterWAM, and CPAR.}
   \vspace{-0.2cm}
   \label{fig:vis_attn}
\end{figure}

\subsubsection{Middle Layer Selection}
Fig. \ref{fig:exp_layer} illustrates the performance trend of middle geometric layer selection from shallow to deep layers. The different layer selections yield similar performance in the ID LIBERO, while more pronounced differences are observed in the OOD LIBERO-Plus. Shallow layers contain more low-level noise, whereas deeper layers focus more on fine-grained future details; both may lack critical dynamic cues of action-relevant features. In contrast, middle layers (Layers 15 and 20) achieve better performance, providing more suitable geometric features for coarse action generation. 

\subsection{Visualization}

To examine the spatial and temporal characteristics of predicted futures, we visualize future reconstructions across timesteps under the more dynamic wrist-camera view. As shown in Figure~\ref{fig:vis_attn}, CPAR achieves competitive reconstruction quality in the illustrated examples with single-step future prediction. While 10-step FastWAM-IDM produces sharper visual textures, CPAR retains the necessary scene layout and geometric structures around robot-object interactions. The feature heatmaps and interaction region comparisons (A and B) further illustrate that CPAR captures localized future variations consistent with the ground truth. These results suggest that current-anchored prediction provides an effective means of future conditioning without iterative denoising.

\section{Conclusion}
In this paper, we revisit the iterative design of existing dual-DiT WAM frameworks, which incurs substantial inference cost. To balance efficiency and performance, we propose CPAR, a simple but effective WAM framework that achieves improvements in future prediction, video-action interaction, and action decoder design. Specifically, we adopt current-anchored one-step future prediction to replace iterative denoising, reducing explicit future prediction overhead. Then, we sparsely route hierarchical video features into a lightweight progressive action decoder. This design enables efficient and robust action generation. Extensive experiments demonstrate that CPAR achieves competitive performance with existing WAMs at a low inference latency. Rather than relying on complex feature fusion mechanisms or stacking auxiliary modules, CPAR offers a promising alternative to accelerate WAM inference while preserving essential future dynamics. 



\definecolor{DeltaPositive}{RGB}{0,114,178}
\definecolor{DeltaNegative}{RGB}{213,94,0}
\newcommand{\dpos}[1]{\textcolor{DeltaPositive}{\ensuremath{+#1}}}
\newcommand{\dneg}[1]{\textcolor{DeltaNegative}{\ensuremath{-#1}}}

{
    \small
    \bibliographystyle{ieeenat_fullname}
    \bibliography{main}
}

\clearpage
\setcounter{page}{1}
\maketitlesupplementary
\pdfbookmark[1]{Supplementary Material}{supplementary}
\appendix
\setcounter{table}{0}
\setcounter{figure}{0}
\setcounter{equation}{0}
\renewcommand{\thetable}{A\arabic{table}}
\renewcommand{\thefigure}{A\arabic{figure}}
\renewcommand{\theequation}{A\arabic{equation}}
\renewcommand{\thealgorithm}{A\arabic{algorithm}}

\setlength{\textfloatsep}{12pt plus 2pt minus 2pt}

\section{Supplementary Experiments}
\subsection{Implementation Details.}
For LIBERO and real-world experiments, we resize each of the two camera images to $224\times224$ and concatenate them horizontally before VAE encoding. For real-world control, we predict end-effector pose deltas relative to the current pose and a binary gripper command. Each training clip contains nine sampled frames spanning 32 control steps, with a sampling stride of four control steps. With $4\times$ temporal downsampling, the VAE encodes these frames into one current latent frame and two future latent frames. We append a linearly projected proprioceptive token to the language context of the video DiT. Training uses two forward passes through the shared video backbone. We apply adaptive average pooling to obtain a $5\times5$ spatial grid per camera for each latent frame. With two cameras and three latent frames (one current and two future), this yields $2\times3\times25=150$ K/V tokens at each selected DiT layer. The progressive action decoder consists of four Transformer layers with a hidden dimension of 768, totaling 43M parameters. We optimize the model using AdamW with $\beta_1=0.9$, $\beta_2=0.95$, and a weight decay of $0.01$. We linearly warm up the learning rate to $10^{-4}$ over the first $5\%$ of training steps and then apply cosine decay to a minimum learning rate of $10^{-6}$. We clip the global gradient norm to 1.0 and use BF16 precision. 

\begin{algorithm}[t]
\caption{CPAR Joint Training}
\label{alg:cpar_training}
\small
\begin{algorithmic}[1]
\Require Dataset $\mathcal D$; trainable parameters $\Theta$
\Require Noise levels $\sigma=(0,(\sigma_h)_{h\in H})$; layers $m,M$
\While{training is not complete}
    \CPARState{Sample a minibatch of video clips, states, instructions, and ground-truth actions from $\mathcal D$}
    \CPARState{$[f_t,F_t^{\mathrm{gt}}]\gets\mathcal E(\text{video clips})$}

    \CPARPart{Current-Anchored Future Prediction}
        \CPARStage{1.Future Dynamics Prediction}
            \CPARState{Sample $\epsilon_h\sim\mathcal N(0,I)$ for $h\in H$}
            \CPARState{$\tilde f_{t+h}\gets(1-\sigma_h)f_t+\sigma_h\epsilon_h$}
            \CPARState{$\hat F_t\gets\pi_{\theta_v}([f_t,\tilde F_t],\sigma\mid s_t,l)$}
            \CPARState{$\mathcal L_{\mathrm{video}}\gets\operatorname{MSE}(\hat F_t,F_t^{\mathrm{gt}})$}
        \EndCPARStage

        \CPARStage{2. K/V Feature Encoding}
            \CPARState{Sample $b\sim\operatorname{Bernoulli}(0.5)$ per example}
            \CPARState{Sample $\eta_h\sim\mathcal N(0,0.1^2 I)$ for $h\in H$}
            \CPARState{$\bar F_t\gets(f_{t+h}^{\mathrm{gt}}+b\eta_h)_{h\in H}$}
            \CPARState{$(Z_t^g,Z_t^f)\gets\pi_{\theta_v}^{[m,M]}([f_t,\bar F_t],0\mid s_t,l)$}
            \CPARState{Construct the action context mask $M_b$}
        \EndCPARStage
    \EndCPARPart

    \CPARPart{Progressive Action Refinement}
        \CPARStage{3. Coarse Action Generation}
            \CPARState{$\hat A_t^{\mathrm{coarse}}\gets\Phi_c(\mathbf 0\mid Z_t^g;M_b)$}
            \CPARState{$\mathcal L_{\mathrm{coarse}}\gets\ell_{\mathrm{act}}(\hat A_t^{\mathrm{coarse}},A_t^{\mathrm{gt}})$}
        \EndCPARStage

        \CPARStage{4. Future Action Refinement}
            \CPARState{Sample $\epsilon_a\sim\mathcal N(0,0.1^2 I)$}
            \CPARState{$\hat A_{t,\mathrm{train}}^{\mathrm{refine}}\gets\Phi_r(A_t^{\mathrm{gt}}+\epsilon_a\mid Z_t^f;M_b)$}
            \CPARState{$\mathcal L_{\mathrm{refine}}\gets\ell_{\mathrm{act}}(\hat A_{t,\mathrm{train}}^{\mathrm{refine}},A_t^{\mathrm{gt}})$}
        \EndCPARStage
        \CPARState{$\mathcal L_{\mathrm{action}}\gets\tfrac12(\mathcal L_{\mathrm{coarse}}+\mathcal L_{\mathrm{refine}})$}
    \EndCPARPart

    \CPARState{$\mathcal L\gets\mathcal L_{\mathrm{video}}+\mathcal L_{\mathrm{action}}$}
    \CPARState{Update $\Theta$ using the minibatch mean of $\mathcal L$, with gradients through both video DiT passes}
\EndWhile
\CPARState{\Return Trained parameters $\Theta$}
\end{algorithmic}
\end{algorithm}

\subsection{Training and Inference Procedures.}
\noindent\textbf{Notation.} We follow the notation in the method section: $H$ denotes the future horizons at the VAE latent resolution, and $T$ denotes the action horizon. $\mathcal E$ is the frozen VAE encoder. $\pi_{\theta_v}^{[m,M]}$ returns the spatially pooled middle- and final-layer features in one forward pass of the shared video DiT. We use $F_t^{\mathrm{gt}}=(f_{t+h}^{\mathrm{gt}})_{h\in H}$ and $\tilde F_t=(\tilde f_{t+h})_{h\in H}$. The cross-attention mask $M_b$ always allows current tokens and allows future tokens only if $b=1$. Current-frame video tokens cannot attend to future tokens. Regression losses ignore padded entries.

\noindent\textbf{Training Process.} Algorithm~\ref{alg:cpar_training} summarizes the joint training procedure. Given a batch data, we first encode the input into current and ground-truth future latents. The Video DiT performs two forward passes: the first predicts future latents using current-anchored initialization, while the second extracts hierarchical K/V features from ground-truth future latents. During K/V Feature encoding, Gaussian noise (standard deviation 0.1) is added to the ground-truth future latents before encoding for half of the training examples, while future K/V tokens are masked for the remaining examples. The extracted middle and final features condition the coarse and refinement decoders, respectively. The two decoders have independent parameters and are supervised separately: the coarse decoder takes zero-initialized actions, while the refinement decoder takes perturbed ground-truth actions. The video and action objectives are jointly optimized with gradients propagated through the video DiT and both action decoders.

\noindent\textbf{Inference Process.} Algorithm~\ref{alg:cpar_inference} describes the inference procedure. Given the current observation, proprioception, and language instruction, CPAR first predicts future latents in a single Video DiT forward pass using current-anchored initialization. The predicted future latents are then re-encoded with the current latent through a second Video DiT forward pass to extract the middle geometric and final future K/V features. Unlike training, predicted future latents are used directly for K/V encoding, with all future features enabled. Finally, the coarse decoder generates an initial action chunk from zero initialization, and the independently parameterized refinement decoder refines it using the final future features. The refined action chunk is returned for execution.

\begin{algorithm}[t]
\caption{CPAR Inference}
\label{alg:cpar_inference}
\small
\begin{algorithmic}[1]
\Require Observation $(I_t,s_t)$; instruction $l$; trained $\Theta$
\Require Noise levels $\sigma$; layers $m,M$; action horizon $T$
\CPARState{$f_t\gets\mathcal E(I_t)$}

\CPARPart{Current-Anchored Future Prediction}
    \CPARStage{1. Future Dynamics Prediction}
        \CPARState{Sample $\epsilon_h\sim\mathcal N(0,I)$ for $h\in H$}
        \CPARState{$\tilde f_{t+h}\gets(1-\sigma_h)f_t+\sigma_h\epsilon_h$}
        \CPARState{$\hat F_t\gets\pi_{\theta_v}([f_t,\tilde F_t],\sigma\mid s_t,l)$}
    \EndCPARStage

    \CPARStage{2. K/V Feature Encoding}
        \CPARState{$(Z_t^g,Z_t^f)\gets\pi_{\theta_v}^{[m,M]}([f_t,\hat F_t],0\mid s_t,l)$}
    \EndCPARStage
\EndCPARPart

\CPARPart{Progressive Action Refinement}
    \CPARStage{3. Coarse Action Generation}
        \CPARState{Initialize an all-zero action chunk $\mathbf 0$ over $T$}
        \CPARState{$\hat A_t^{\mathrm{coarse}}\gets\Phi_c(\mathbf 0\mid Z_t^g)$}
    \EndCPARStage

    \CPARStage{4. Future Action Refinement}
        \CPARState{$\hat A_t^{\mathrm{refine}}\gets\Phi_r(\hat A_t^{\mathrm{coarse}}\mid Z_t^f)$}
    \EndCPARStage
\EndCPARPart
\CPARState{\Return $\hat A_t^{\mathrm{refine}}$}
\end{algorithmic}
\end{algorithm}

\subsection{Layer Architecture}
\begin{figure}[!th]
  \centering
   \includegraphics[width=1.0\linewidth]{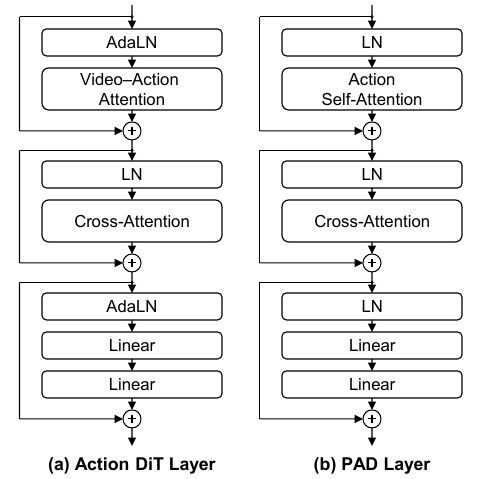}
   \caption{Layer architecture of action DiT and progressive action decoder (PAD). }
   \label{fig:block}
   \vspace{-0.1cm}
\end{figure}

Figure~\ref{fig:block} illustrates the architectural difference between a progressive action decoder (PAD) layer and an action DiT layer in FastWAM. The coarse and refinement blocks of PAD each stack two layers and have independent parameters. The differences concern how these layers exchange information and incorporate conditioning. In Action DiT, action queries first attend to concatenated video and action keys and values, followed by cross-attention to language and proprioceptive context. PAD first models interactions among action tokens through self-attention, then incorporates pooled video features through cross-attention. Both layers use GELU as the activation function between the two linear transformations in the feed-forward network. The normalization also differs. Action DiT uses timestep-conditioned adaptive LayerNorm (AdaLN) in its first attention and feed-forward branches, whereas PAD uses standard LayerNorm (LN). Both therefore retain a similar Transformer architecture, with attention inputs and normalization tailored to iterative denoising and direct action regression.

\subsection{More Latency Details}
\label{app:latency}
Using the same latency measurement methodology as in A100, we further compare inference latency across methods on a workstation equipped with a 24-GB NVIDIA  4090 GPU and an AMD EPYC 9124 CPU. Table~\ref{tab:latency_4090} reports both component-wise and end-to-end inference latency. Overall latency is measured without component-level instrumentation. Component latencies are collected in a separate profiling pass using CUDA events within complete inference calls. For methods following the image-then-execute paradigm, we further break down the video DiT latency into future prediction and K/V feature encoding. All methods tested on batch size 1 and are evaluated on 32-step action chunks using CUDA 12.8. We perform 10 warm-up iterations followed by 100 timed runs.

\begin{table*}[t]
  \centering
  \small
  \caption{Inference latency on an NVIDIA 4090. Values are mean ± standard deviation in milliseconds.}
  \label{tab:latency_4090}
  \setlength{\tabcolsep}{5pt}
  \renewcommand{\arraystretch}{1.15}
  \resizebox{0.95\textwidth}{!}{%
    \begin{tabular}{lccccc}
      \toprule
      Method & VAE & Video & K/V Enc. & Action & Overall \\
      \midrule
      FastWAM       & $8.79 \pm 0.04$ & $30.08 \pm 0.09$  & --               & $300.86 \pm 0.59$ & $345.34 \pm 2.49$ \\
      FastWAM-IDM    & $8.39 \pm 0.01$ & $295.10 \pm 0.40$ & $29.76 \pm 0.17$ & $305.65 \pm 1.78$ & $644.49 \pm 2.08$ \\
      FastWAM-Joint & $8.35 \pm 0.01$ & --                & --               & --                & $599.60 \pm 1.71$ \\
      FasterWAM     & $8.33 \pm 0.01$ & $30.42 \pm 0.13$  & --               & $201.22 \pm 0.80$ & $248.35 \pm 1.04$ \\
      FastWAM-Joint ($\Delta$-flow) & $50.08 \pm 0.02$ & -- & -- & -- & $116.69 \pm 0.44$ \\
      \rowcolor{gray!13}
      CPAR   & $7.99 \pm 0.02$ & $29.29 \pm 0.01$  & $28.99 \pm 0.01$ & $0.43 \pm 0.00$   & $69.38 \pm 0.25$ \\
      \bottomrule
    \end{tabular}%
   }
  \par\smallskip
  \begin{minipage}{\textwidth}
    \footnotesize
  \end{minipage}
  \vspace{-0.4cm}
\end{table*}

\begin{table*}[t]
\vspace{-0.1cm}
\centering
\caption{Ablation study on the effect of K/V feature sources in the IDM training paradigm. }
\label{tab:kv_source}
\small
\setlength{\tabcolsep}{3pt}
\renewcommand{\arraystretch}{1.12}
\begin{tabularx}{0.95\textwidth}{
    >{\raggedright\arraybackslash}p{0.15\textwidth}
    *{8}{>{\raggedleft\arraybackslash}X}
}
\toprule
Training & Camera & Robot & Lang. & Light & Backg. & Noise & Layout & Avg. \\
\midrule
Predicted Future & 43.51 & 56.19 & 87.76 & 94.58 & 36.22 & 58.68 & 68.98 & 63.70 \\
Clean GT         & 53.10 & 66.32 & 90.89 & 96.32 & 64.22 & 81.20 & 79.93 & 76.00 \\
\rowcolor{gray!13}
Noisy GT         & 59.85 & 66.84 & 90.96 & 96.67 & 68.87 & 83.07 & 81.38 & 78.23 \\
\bottomrule
\end{tabularx}
\vspace{-0.2cm}
\end{table*}

\begin{table*}[!t]
\centering
\caption{Comparison across MIP implementation variants. Integration denotes that PAD does not separate coarse and refine blocks.}
\label{tab:supp_mip}
\small
\setlength{\tabcolsep}{3pt}
\renewcommand{\arraystretch}{1.12}
\begin{tabularx}{0.95\textwidth}{
    >{\raggedright\arraybackslash}p{0.15\textwidth}
    *{8}{>{\raggedleft\arraybackslash}X}
}
\toprule
Implementation  & Camera & Robot & Lang. & Light & Backg. & Noise & Layout & Avg. \\
\midrule
Integration & 43.51 & 66.49 & 88.19 & 96.39 & 55.68 & 62.81 & 73.47 & 69.51 \\
\rowcolor{gray!13}
Separate    & 59.85 & 66.84 & 90.96 & 96.67 & 68.87 & 83.07 & 81.38 & 78.23 \\
\bottomrule
\end{tabularx}
\vspace{-0.2cm}
\end{table*}

For CPAR, the video DiT forward performs one-step future prediction, followed by a separate K/V encoding pass, while action decoder consists of coarse-to-refinement regression. Compared with FastWAM-IDM, CPAR reduces the overall latency from 644.49 ms to 69.38 ms, achieving a 9.29$\times$ speedup by replacing iterative video and action denoising with one-step future prediction and progressive action regression. FasterWAM follows an inference paradigm similar to FastWAM, using one-pass future-aware K/V caching while retaining 10-step action denoising. Despite the additional K/V encoding pass, CPAR achieves 3.58$\times$ lower end-to-end latency than FasterWAM (69.38 ms vs. 248.35 ms). These results further demonstrate that CPAR's streamlined architecture yields clear improvements in inference efficiency.

\begin{figure}[t]
  \centering
   \includegraphics[width=1.0\linewidth]{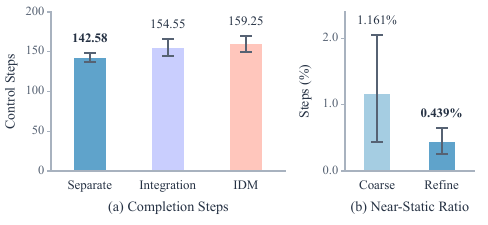}
   \caption{Action execution analysis on LIBERO-Plus. (a) Average control steps required for task completion. (b) Near-static step ratios of coarse and refined action execution. All methods are evaluated at the same control frequency on the same 100 commonly successful episodes.}
   \label{fig:action_analysis}
\end{figure}

\begin{figure}[t]
  \centering
   \includegraphics[width=1.0\linewidth]{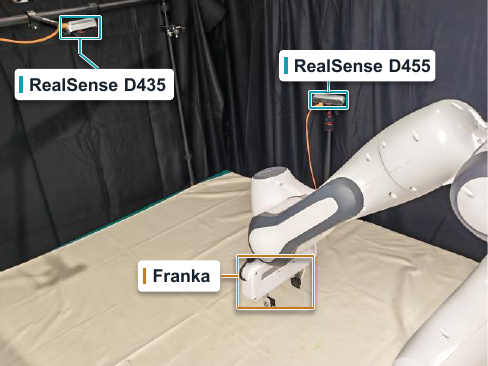}
   \caption{Hardware Setting.}
   \label{fig:supp_hardware}
\end{figure}

\subsection{Effect of K/V Source}
\label{sec:supp_reconstruction}
Motivated by the stochastic noise injection strategy in MIP, we add mild Gaussian noise (standard deviation 0.1) to ground-truth future latents during K/V feature encoding, aiming to account for potential deviations in predicted future features at inference. We compare three training configurations: Predicted Future, which uses predicted future latents; Clean GT, which uses unperturbed ground-truth future latents following the initial IDM training setup; and Noisy GT, which applies Gaussian perturbation to ground-truth future latents. All configurations use predicted future features for K/V encoding at inference. As shown in Table \ref{tab:kv_source}, Clean GT improves the average LIBERO-Plus success rate from 63.70\% to 76.00\% over Predicted Future, while Noisy GT further increases it to 78.23\%. The gains are observed across all seven evaluation categories. These results suggest that mild noise perturbation broadens the range of future features encountered during training and improves the robustness of action prediction.

\begin{figure*}[th]
  \centering
   \includegraphics[width=1.0\linewidth]{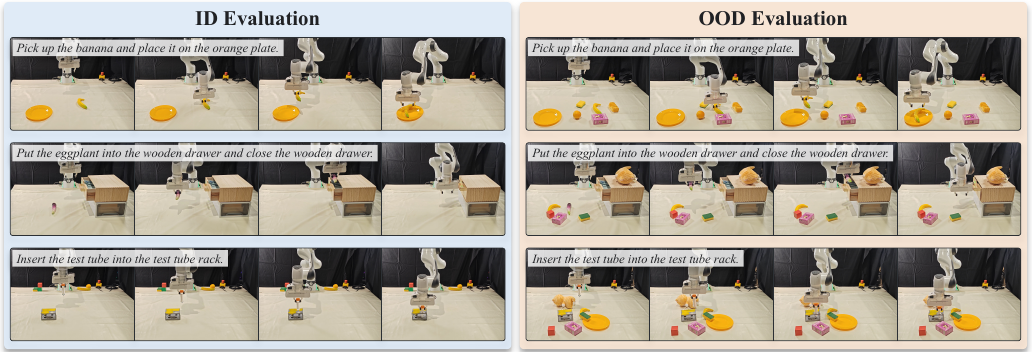}
   \caption{Real-world rollout examples on ID and OOD evaluation.}
   \label{fig:supp_real}
\end{figure*}

 \begin{figure*}[th]
  \centering
   \includegraphics[width=1.0\linewidth]{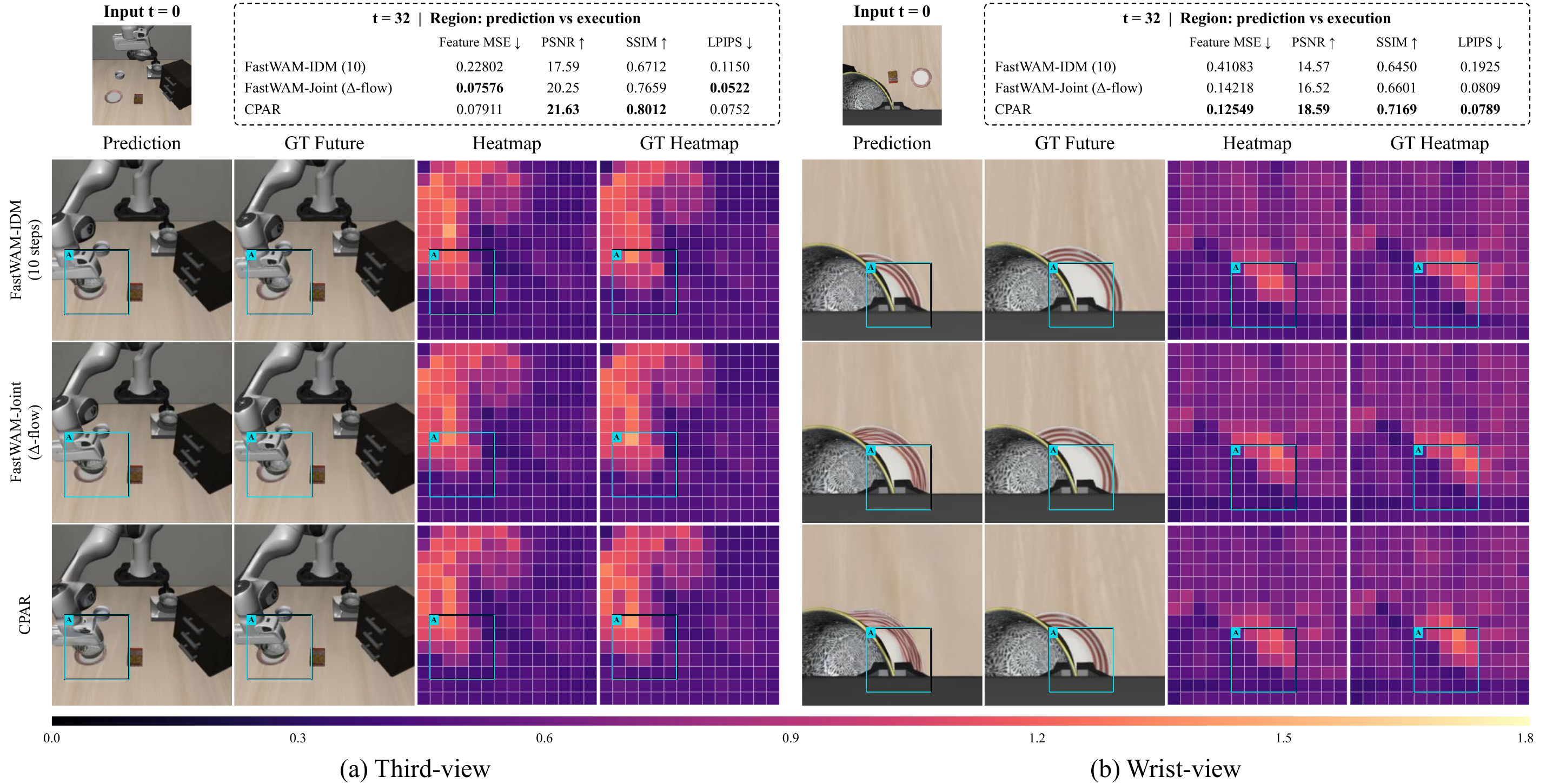}
   \caption{Visualization  of future prediction and reconstruction on third-view and wrist-view cameras. }
   \label{fig:supp_reconstruction}
   \vspace{-0.4cm}
\end{figure*}

\subsection{MIP Implementation Clarification}
As shown in Table~\ref{tab:supp_mip}, directly applying the original MIP leads to lower overall performance than separate design in our setting. The original Integration setting directly implements two-step MIP action prediction across the entire action decoder, without explicitly separating the coarse and refinement stages into dedicated blocks. In contrast, our decoupled design realizes two-step prediction through two separate blocks, each operating on evolution features from a different layer of the video DiT. This comparison supports that separating the coarse and refinement stages is effective. By assigning features from different abstraction levels to dedicated blocks at distinct prediction stages, the decoupled design allows the lightweight action decoder to learn separate feature-to-action mappings, rather than requiring a single compact decoder to jointly accommodate heterogeneous video representations. This provides a more structured way to implement iterative action prediction within a lightweight action decoder.

Beyond success rates, we further analyze the execution behavior of different action decoding strategies on LIBERO-Plus. For a controlled comparison, we select 100 episodes successfully completed by all evaluated methods, with 25 episodes per task suite covering seven perturbation categories. All methods are evaluated from identical initial states under the same perturbation configurations. As shown in Figure~\ref{fig:action_analysis}(a), the separate design requires fewer control steps on average than Integration and FastWAM-IDM. Moreover, Figure~\ref{fig:action_analysis}(b) shows that refinement reduces the near-static step ratio from 1.161\% to 0.439\%. A control step is considered near-static when the end-effector translation, rotation, and gripper joint displacement (L2 norm) are below 0.5 mm, 0.5$^\circ$, and 0.1 mm, respectively. These observations suggest that progressive action refinement can improve execution efficiency to some extent.

\subsection{Real-World Evaluation}
\label{sec:supp_real}
 As shown in Figure~\ref{fig:supp_hardware}, the real-world evaluation is conducted using a Franka robot arm with RealSense D435 and D455 cameras. Figure~\ref{fig:supp_real} presents representative execution trajectories of CPAR across three manipulation tasks under both ID and OOD settings, covering pick-and-place, articulated-object interaction, and insertion. The ID and OOD examples illustrate robot execution under nominal and perturbed scene configurations, respectively. Further details of the real-world comparisons are provided in the supplementary video.

\subsection{Additional Visualization of Future Predictions}
\label{sec:supp_reconstruction}
To further examine the visual quality and spatial structure of predicted futures, we compare CPAR with FastWAM-IDM and FastWAM-Joint ($\Delta$-flow), which represent iterative future denoising and history-based future shortcut prediction, respectively. Figure~\ref{fig:supp_reconstruction} presents qualitative predictions on both third-view and wrist-view cameras, together with localized feature heatmaps and auxiliary reconstruction metrics. While FastWAM-IDM produces sharper global reconstructions, CPAR maintains the overall scene structure and similar spatial emphasis in motion-relevant regions. Compared with the history-based shortcut of $\Delta$-flow, CPAR achieves comparable reconstruction quality in the illustrated examples across both views. The quantitative metrics are provided as auxiliary references to complement the qualitative comparisons. These observations, together with the policy evaluations in the main paper, suggest that current-anchored prediction offers an effective alternative for future-conditioned action generation while relying only on the current observation and avoiding additional historical-frame encoding.

\end{document}